\documentclass[11pt]{article}

\usepackage[final]{acl}
\usepackage{kotex}

\usepackage{times}
\usepackage{latexsym}

\usepackage[T1]{fontenc}
\usepackage[utf8]{inputenc}

\usepackage{microtype}

\usepackage{inconsolata}

\usepackage{graphicx}
\usepackage{float}
\usepackage{subcaption}
\usepackage{booktabs}
\usepackage{tabularx}
\usepackage{array}
\usepackage{caption}
\newcolumntype{Y}{>{\centering\arraybackslash}X}
\usepackage{pgfplots}
\pgfplotsset{compat=1.18}

\newcommand\blfootnote[1]{%
  \begingroup
  \renewcommand\thefootnote{}\footnote{#1}%
  \addtocounter{footnote}{-1}%
  \endgroup
}

\title{Parametric Studio: Interactive Parameter-Space Exploration for Understanding Large Language Models}

\author{
  \textbf{Doyun Kim}$^{1,*}$ \quad
  \textbf{Seonghyeon Cho}$^{1,*}$ \quad
  \textbf{Dongjun Kim}$^{2}$ \quad
  \textbf{Giyoon Jang}$^{1}$ \\
  \textbf{Sihyeon Lee}$^{1}$ \quad
  \textbf{Chanwoo Kim}$^{1}$ \quad
  \textbf{Jiwoo Kum}$^{1}$ \quad
  \textbf{Chanjun Park}$^{1,\dagger}$ \\
  $^{1}$Soongsil University \quad
  $^{2}$Upstage AI \\
  \texttt{\{doyunkim, chosh040, jyjang1130, sihyeon2988, kcw4776, goldi1204\}@soongsil.ac.kr} \\
  \texttt{junkim@upstage.ai} \quad
  \texttt{chanjun.park@ssu.ac.kr} 
}

\begin{document}
\maketitle
\blfootnote{$^\dagger$ Corresponding Author}
\blfootnote{$^{*}$These authors contributed equally}
\begin{abstract}
Large Language Models (LLMs) have demonstrated remarkable capabilities across a wide range of tasks, yet exploring how these capabilities are internally represented remains challenging. Recent advances in parameter-space analysis suggest that specific capabilities are associated with localized parameter regions, but existing analyses are largely conducted through offline scripts and static visualizations, limiting interactive exploration of internal capability representations. We present \textit{Parametric Studio}, an interactive system for exploring, visualizing, and controlling LLMs at the parameter level. The system integrates capability-specific region localization, prompt-dependent runtime analysis, comparison across models and capabilities, and knob-based intervention into a unified interface. Through demonstration scenarios, we show that Parametric Studio turns offline parameter-space analysis into a practical exploratory workflow for comparing regions across diverse capabilities, inspecting prompt-dependent internal patterns, and testing how parameter-level interventions affect model behavior. A demo video is available at \url{https://youtu.be/_40l3TLyZ0o}.
\end{abstract}

\section{Introduction}
Large Language Models (LLMs) have demonstrated remarkable capabilities across a wide range of tasks, making them increasingly important for real-world applications~\cite{comanici2025gemini}. As these capabilities continue to improve, understanding how they are internally represented and function within a model has become a fundamental challenge for interpretability, model debugging, and reliable deployment~\cite{rai2024practical}. While model performance can be readily assessed through benchmarks or human evaluation, understanding \emph{how} an LLM acquires and expresses a particular capability remains substantially more difficult than measuring \emph{how well} it performs.

A promising direction toward addressing this challenge is parameter-space analysis, which investigates how model capabilities are organized within the internal parameters of an LLM. Recent studies have shown that specific capabilities are associated with distinct parameter regions and that modifying these regions can selectively influence model behaviors~\cite{kim2026exploring, kim2025benchmark}. These findings suggest that capability-specific parameter representations provide a complementary perspective for understanding the internal functional organization of LLMs beyond output-level observations.

Despite this progress, parameter-space analysis remains largely an offline research workflow. Researchers typically identify capability-related parameter regions, visualize activation statistics, perform intervention experiments, and evaluate behavioral changes using separate scripts and analysis tools. Consequently, exploring internal capability representations becomes an iterative and fragmented process that requires repeatedly switching between multiple environments. More importantly, existing approaches provide little support for interactively exploring hypotheses about capability representations, making it difficult to seamlessly connect parameter activations, parameter interventions, and resulting model behaviors within a single exploratory workflow.

To address these limitations, we present \textit{Parametric Studio}~\footnote{https://github.com/SSU-NLP/parametric-studio}, an interactive system for exploring capability representations in LLMs through parameter-level analysis\footnote{An overview of the interface is provided in Appendix~\ref{app:parametric-studio-overview}.}. Parametric Studio transforms parameter-space analysis from an offline analytical process into an interactive exploratory experience by integrating capability localization, real-time activation visualization, and intuitive parameter-level intervention into a unified interface. Users can identify capability-related parameter regions, observe how these regions respond to different prompts during inference, and immediately examine how varying intervention strengths influence model behavior through an intuitive knob-based interface. This interactive workflow enables users to continuously observe, refine, and validate hypotheses about internal capability representations without leaving a single environment.

Although Parametric Studio is designed as a general framework for interactive exploration of capability representations, this paper focuses on \emph{coding capability} as an initial case study. Code generation provides an appropriate first target because prior work has consistently identified localized parameter representations and measurable behavioral changes under parameter interventions~\cite{kim2026exploring}, enabling systematic validation of our interaction paradigm. While the current implementation focuses on coding capability, the proposed framework is independent of any specific capability and provides a foundation for interactive exploration of diverse capability-specific parameter representations as similar findings become available.

\begin{figure*}[t]
    \centering
    \includegraphics[width=\textwidth]{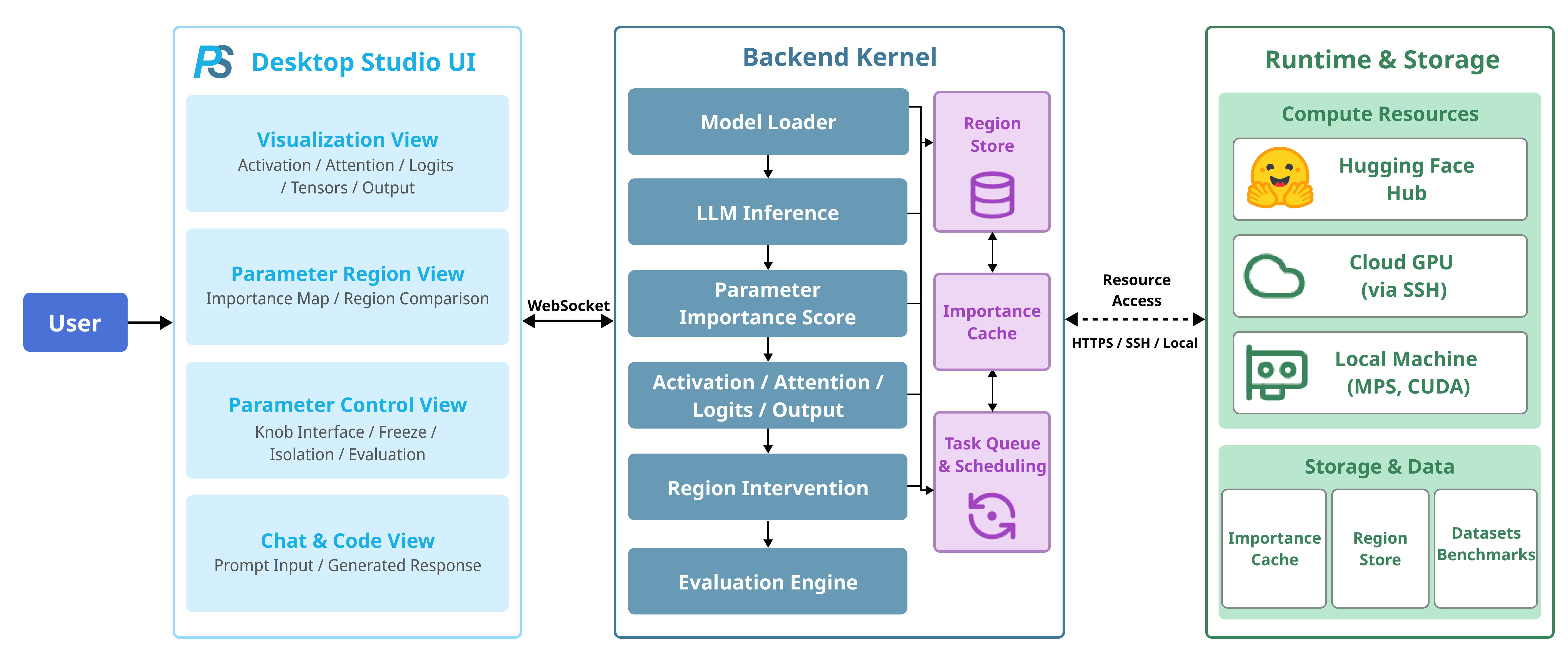}
    \caption{
    Overall architecture of Parametric Studio. The desktop studio UI supports runtime visualization, parameter region inspection, parameter control, and chat-based code interaction. The backend kernel communicates with the UI through WebSocket and manages model loading, inference, parameter importance computation, runtime signal analysis, region intervention, and task scheduling. Runtime and storage components support Hugging Face model loading, cloud GPUs via SSH, local MPS and CUDA environments, cached importance scores, saved parameter regions, and benchmark datasets.
    }
    \label{fig:parametric-architecture}
\end{figure*}

\section{Related Work}

\subsection{Analyzing Capability Representations}
Recent studies have increasingly investigated how capabilities are internally represented in LLMs by analyzing hidden activations, layer-wise computations, and parameter importance~\cite{zhao2023survey, rai2024practical, zhang2024towards}. Rather than treating model capabilities as uniformly distributed throughout a network, these studies suggest that specific capabilities are associated with identifiable internal representations.

Several approaches analyze these representations from complementary perspectives. Activation patching estimates the causal contribution of intermediate activations by replacing hidden states across different inference conditions, enabling analysis of the internal components responsible for model predictions~\cite{zhang2024towards}. More recently, gradient-based parameter analysis has shown that coding capability is associated with localized parameter regions, providing evidence that specific capabilities can be linked to distinct parameter representations~\cite{kim2026exploring}. Collectively, these studies demonstrate that capability-specific representations can be identified and analyzed within LLMs.

However, existing approaches primarily rely on offline analysis pipelines and static visualizations, providing limited support for interactively exploring capability representations during inference.

\subsection{Parameter-level Intervention}
Another line of research investigates how model behavior can be modified through parameter-level intervention~\cite{fang2025alphaedit, ilharco2022editing}. Representative approaches such as ROME and MEMIT directly edit model parameters to modify factual knowledge without retraining the entire model~\cite{meng2022locating, meng2022mass}. Recent work further shows that selectively perturbing capability-specific parameter regions can influence downstream task performance, suggesting that localized parameter regions play functional roles in model behavior~\cite{kim2026exploring}.

While these studies establish effective methods for parameter editing and intervention, they primarily focus on algorithm development and quantitative evaluation. In contrast, Parametric Studio provides an interactive environment that unifies capability localization, real-time activation visualization, and parameter-level intervention, enabling users to directly explore and investigate the functional roles of capability-specific parameter representations within a single workflow.

\section{Parametric Studio}
\subsection{Parametric Studio Architecture}
We present the system architecture of Parametric Studio, which supports interactive parameter-region analysis for LLMs. As illustrated in Figure~\ref{fig:parametric-architecture}, the system consists of three primary components: Desktop Studio UI, Backend Kernel, and Runtime \& Storage.

\paragraph{Desktop Studio UI.}
The Desktop Studio UI provides an interactive workspace for parameter-region exploration. It includes views for inspecting runtime signals such as activations, attention values, logits, tensors, and generated outputs. It also supports parameter region inspection, region comparison, knob-based parameter control, and chat-based interaction. Through this interface, users can submit prompts or datasets, inspect localized regions, and control selected regions without directly modifying backend code.

\paragraph{Backend Kernel.}
The Backend Kernel manages the core analysis workflow of Parametric Studio. It loads target models, performs LLM inference, computes parameter importance scores, and extracts capability-related parameter regions. It also handles runtime signal analysis, region intervention, and task scheduling. The desktop UI communicates with the backend through WebSocket messages, enabling interactive updates between user actions and backend model operations.

\paragraph{Runtime \& Storage.}
The Runtime \& Storage component provides the computational and persistent storage infrastructure required by Parametric Studio. It supports model loading from Hugging Face and model execution on local MPS and CUDA environments, as well as remote cloud GPUs via SSH. It also maintains cached importance scores, saved parameter regions, datasets, and benchmark results, allowing users to reuse previously computed regions for later comparison, intervention, and evaluation.

\subsection{Parametric Studio Functionality}
Parametric Studio provides a three-step workflow for parameter-level analysis: localizing capability-related parameter regions, exploring their prompt-dependent behavior during inference, and intervening on selected regions to examine their effects on model behavior.

\subsection*{Step 1. Capability Localization}
The workflow begins by identifying parameter regions associated with a target capability. In Parametric Studio, a target capability refers to the behavior that users want to analyze, such as code generation, mathematical reasoning, or commonsense reasoning. Capability-specific data denotes a set of input examples that elicit the target behavior.

To identify capability-specific parameter regions, Parametric Studio adopts the Parameter Importance Scoring method proposed by Kim et al.~\cite{kim2026exploring}. Given capability-specific examples $\mathcal{D}=\{x_i\}_{i=1}^{N}$, the importance score of each parameter $\theta_j$ is computed as:

\begin{equation}
S_j = \sum_{i=1}^{N} \left| \theta_j \cdot \frac{\partial \mathcal{L}(x_i)}{\partial \theta_j} \right|.
\end{equation}

Parametric Studio then selects the top-$k\%$ parameters within each parameter tensor according to $S_j$, where users can choose $k \in \{0.5, 1, 5\}$. The resulting regions serve as references for subsequent visualization, comparison, and intervention. Parametric Studio visualizes these regions through layer-wise and module-wise views, allowing users to inspect how capability-related parameters are distributed across the model. Figure~\ref{fig:ability-spots} provides additional examples of capability-specific parameter regions identified from different ability datasets.

\subsection*{Step 2. Interactive Capability Exploration}
After capability localization, users can interactively explore how a given prompt is processed by the model during inference, including how the identified parameter regions participate in response generation. When a prompt is submitted, Parametric Studio generates the model output and visualizes parameter activations across the entire parameter space in real time, rather than limiting the view to the localized capability-related regions. The \textit{Activations} view shows prompt-dependent activation patterns across layers and modules, and further supports synchronized visualization across multiple models, enabling users to compare how different models respond to the same input. Additional examples of runtime activation comparisons across models are shown in Figure~\ref{fig:activation-comparison-quicksort}. In addition, the interface provides \textit{Attention}, \textit{Logits}, and \textit{Output} views, allowing users to inspect token-level attention patterns, token prediction behavior, and generated responses within the same exploratory environment.

Beyond runtime signals, Parametric Studio further analyzes the parameter-level contribution of the prompt-output pair. The submitted prompt and generated output are fed back into the same model, and prompt-specific Parameter Importance Scores are computed using the gradient-weight scoring scheme introduced in Step 1. The resulting scores are normalized to a 0--100 scale and compared with previously localized capability regions, allowing users to examine which regions are most closely associated with the current response.

\subsection*{Step 3. Interactive Parameter-level Intervention}
Beyond observation and comparison, Parametric Studio enables knob-based manipulation of localized parameter regions and benchmark-based evaluation of behavioral changes. Users can set the selected region parameters to zero and measure the resulting performance change, allowing them to examine how removing a localized region affects model behavior.

Parametric Studio also supports freeze-based training with benchmark evaluation. Users can freeze either the selected parameter region or the remaining non-region parameters during continued training, and then compare the resulting performance with alternative training settings such as full fine-tuning. This allows users to analyze how different parameter-level training strategies affect the target capability.

\section{Experiments}

\subsection{Experimental Setup}
\paragraph{Datasets}
We evaluate Parametric Studio using \emph{coding capability} as an initial case study, as prior work has demonstrated localized parameter representations and measurable behavioral changes under parameter-level interventions~\cite{kim2026exploring}. To identify coding-specific parameter regions, we use the \texttt{nampdn-ai/tiny-codes}~\cite{nam_pham_2023} dataset to compute parameter importance scores from source code. Since the dataset primarily consists of code, it provides suitable supervision for localizing parameter regions associated with code generation while minimizing the influence of general natural language understanding. 

For freeze-based training experiments, we use the Python subset of MBPP~\cite{austin2021program} as the continued training data. After training, we evaluate the resulting models using HumanEvalPack~\cite{muennighoff2024octopack} to measure changes in code-generation performance.

To provide comparison regions beyond coding, we also use the ability datasets adopted in Benchmark Profiling~\cite{kim2025benchmark} to identify non-coding capability regions, including reasoning, commonsense causality, context recall, and deductive reasoning. These regions allow us to compare prompt-specific importance patterns against both coding-related and non-coding capability regions.

% For prompt-specific analysis, we use a Python quicksort prompt to compute a prompt-specific parameter importance map, which is then compared with stored coding and non-coding capability-specific region maps.

\paragraph{Models}
We demonstrate Parametric Studio using four representative LLMs: Qwen2.5-1.5B~\cite{qwen2}, Qwen2.5-Coder-1.5B-Instruct~\cite{hui2024qwen2}, DeepSeek-Coder-6.7B-Base~\cite{guo2024deepseek}, and Mistral-7B-v0.3~\footnote{\url{https://huggingface.co/mistralai/Mistral-7B-v0.3}}. These models cover both general-purpose and code-specialized LLMs with diverse architectures and pretraining objectives, allowing us to evaluate the generality of Parametric Studio across different model families.

\paragraph{Metrics}
We use two metrics to evaluate the relationships between localized parameter regions and prompt-specific importance patterns.

First, we use Jaccard Overlap to measure how much two parameter region masks overlap~\cite{paganini2020iterative}. 
Given two selected parameter sets $A$ and $B$, the Jaccard Overlap is defined as:
\begin{equation}
J(A,B) = \frac{|A \cap B|}{|A \cup B|}.
\end{equation}
A higher Jaccard score indicates that the two regions share a larger fraction of selected parameters. 
We use this metric to quantify the overlap between different capability-specific parameter regions.

% Second, we use Mean Absolute Difference (MAD) to compare normalized parameter importance maps~\cite{he2015supercnn}. 
% Given two normalized layer-module score maps $A$ and $B$ over the same set of cells $\Omega$, MAD is defined as:
% \begin{equation}
% \mathrm{MAD}(A,B) =
% \frac{1}{|\Omega|}
% \sum_{c \in \Omega}
% |A_c - B_c|.
% \end{equation}
% Here, $A_c$ and $B_c$ denote the normalized importance scores of cell $c$, where each cell corresponds to a layer-module pair. Lower MAD values indicate more similar importance patterns across the layer-module space.

Second, we use Mean Absolute Difference (MAD) to compare a prompt-specific importance map with a stored capability-specific region map. This allows us to measure which localized region is most closely aligned with the parameter importance pattern induced by a given prompt. Given two normalized layer-module importance maps $A$ and $B$ over the same set of layer-module positions $\Omega$, MAD is defined as:
\begin{equation}
\mathrm{MAD}(A,B) =
\frac{1}{|\Omega|}
\sum_{p \in \Omega}
|A_p - B_p|.
\end{equation}
Here, each position $p$ corresponds to a specific layer and module pair, and $A_p$ and $B_p$ denote the normalized importance scores at that position. Lower MAD values indicate more similar importance patterns across layers and modules.

\begin{figure}[t]
    \centering
    \begin{subfigure}{0.48\columnwidth}
        \centering
        \includegraphics[width=\linewidth]{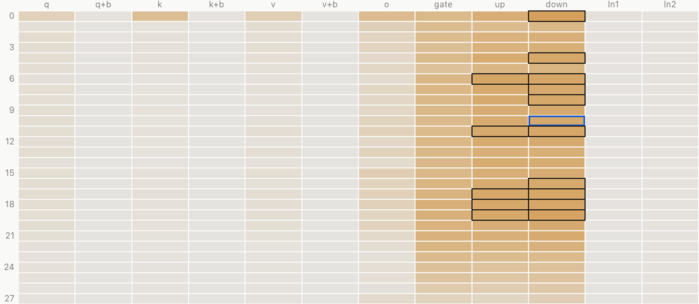}
        \caption{Java (brown)}
        \label{fig:java-spot}
    \end{subfigure}
    \hfill
    \begin{subfigure}{0.48\columnwidth}
        \centering
        \includegraphics[width=\linewidth]{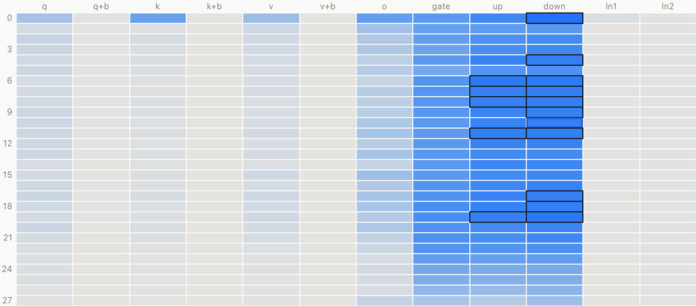}
        \caption{C++ (blue)}
        \label{fig:cpp-spot}
    \end{subfigure}

    \vspace{0.5em}

    \begin{subfigure}{0.48\columnwidth}
        \centering
        \includegraphics[width=\linewidth]{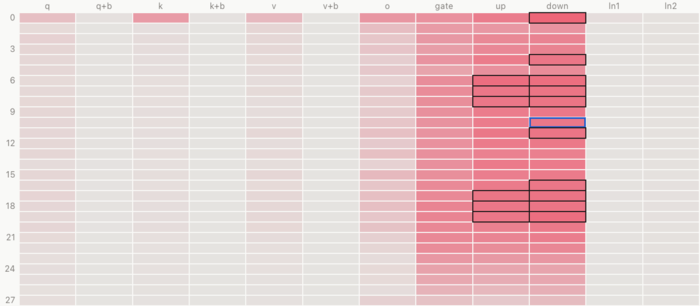}
        \caption{Python (pink)}
        \label{fig:python-spot}
    \end{subfigure}
    \hfill
    \begin{subfigure}{0.48\columnwidth}
        \centering
        \includegraphics[width=\linewidth]{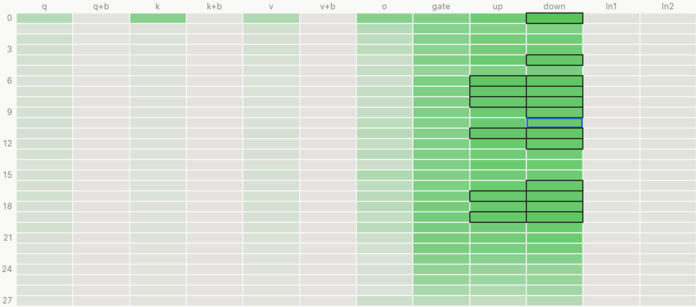}
        \caption{JavaScript (green)}
        \label{fig:js-spot}
    \end{subfigure}

    \caption{
    Interactive localization of programming-language-specific parameter regions in Qwen2.5-1.5B. Parametric Studio visualizes parameter importance maps for (a) Java in brown, (b) C++ in blue, (c) Python in pink, and (d) JavaScript in green.
    }
    \label{fig:language-spots}

    \vspace{0.75em}

    \small
    \setlength{\tabcolsep}{6pt}
    \begin{tabularx}{\columnwidth}{YY}
    \toprule
    \textbf{Parameter Region Pair} & \textbf{Jaccard Overlap} \\
    \midrule
    Python $\cap$ Java        & 61.3\% \\
    Python $\cap$ C++         & 60.9\% \\
    Python $\cap$ JavaScript  & 60.4\% \\
    Java $\cap$ C++           & 73.7\% \\
    Java $\cap$ JavaScript    & 74.1\% \\
    C++ $\cap$ JavaScript     & 69.3\% \\
    \bottomrule
    \end{tabularx}

    \captionof{table}{
    Pairwise Jaccard overlap scores between parameter regions associated with different programming language inputs.
    }
    \label{tab:pairwise-jaccard}
\end{figure}

\subsection{Demonstration Scenarios}
We evaluate Parametric Studio through three representative demonstration scenarios, each corresponding to one stage of the proposed parameter-space exploration workflow.

We first demonstrate \textbf{capability localization} by identifying coding-specific parameter regions and visualizing their distributions within a single model. Specifically, we localize Java, C++, Python, and JavaScript-specific regions and compare their spatial distributions and overlaps.

% Next, we demonstrate \textbf{interactive capability exploration} using a Python code-generation prompt. Parametric Studio compares the prompt-specific importance pattern with previously localized coding-related and non-coding regions, allowing users to examine which capability region is most closely associated with the generated response.

Next, we demonstrate \textbf{interactive capability exploration} using a Python code-generation prompt that asks the model to write a quicksort program. Parametric Studio compares the prompt-specific importance pattern with localized coding-related and non-coding regions, allowing users to examine which capability region is most closely associated with the generated response.

Finally, we demonstrate \textbf{interactive parameter-level intervention} through freeze-based training. Users can select localized parameter regions, freeze either the selected regions or the remaining non-region parameters, and compare the resulting performance with full fine-tuning.

\begin{table}[t]
\centering
\small
\setlength{\tabcolsep}{6pt}
\begin{tabularx}{\columnwidth}{lXXX}
\toprule
\textbf{Region} & \textbf{0.5\%} & \textbf{1\%} & \textbf{5\%} \\
\midrule
Python              & 9.2  & 5.6  & \textbf{4.6} \\
Java                & \textbf{8.7}  & 5.6  & 4.9 \\
C++                 & 8.8  & \textbf{5.5} & 4.6 \\
JavaScript          & 15.5 & 12.8 & 4.6 \\
\midrule
Reasoning           & 14.9 & 12.4 & 7.4 \\
Commonsense Causality & 14.7 & 11.9 & 7.0 \\
Context Recall      & 14.1 & 11.2 & 8.6 \\
Deductive Reasoning & 16.9 & 16.5 & 11.0 \\
\bottomrule
\end{tabularx}
\caption{
MAD comparison between the prompt-specific parameter importance map from Qwen2.5-1.5B and stored capability-specific region maps. Lower values indicate stronger alignment with the parameter importance pattern induced by the Python quicksort prompt.
}
\label{tab:prompt-mad}
\end{table}

\subsection{Results}

\paragraph{Capability-specific Parameter Localization}
Figure~\ref{fig:language-spots} visualizes the localized parameter importance maps for Java, C++, Python, and JavaScript, and Table~\ref{tab:pairwise-jaccard} reports their pairwise Jaccard overlap scores. Java $\cap$ JavaScript shows the highest overlap (74.1\%), followed by Java $\cap$ C++ (73.7\%), whereas Python shows lower overlap with the other language-specific regions.

These results demonstrate that Parametric Studio enables users to compare localized parameter regions both visually and quantitatively. Additional non-coding capability region visualizations are provided in Appendix~\ref{app:additional-capability-regions}.

\paragraph{Interactive Capability Exploration}
Table~\ref{tab:prompt-mad} compares the prompt-specific parameter importance map from a Python code-generation prompt with previously localized parameter regions using MAD. Overall, programming-language-specific regions show lower MAD values than non-coding regions, indicating stronger alignment with the prompt-specific importance pattern. At the 5\% ratio, the Python, C++, and JavaScript regions achieve the lowest MAD, while non-coding regions such as reasoning, context recall, and deductive reasoning remain relatively distant.

These results show that Parametric Studio supports interactive capability exploration by allowing users to relate a given prompt and response to previously localized parameter regions. We also provide supplementary runtime activation visualizations across multiple models in Appendix~\ref{app:runtime-activation-comparison}.

\begin{table}[t]
\centering
\small
\setlength{\tabcolsep}{5pt}
\begin{tabularx}{\columnwidth}{lYYY}
\toprule
\textbf{Model / Setting} & \textbf{Epoch 1} & \textbf{Epoch 2} & \textbf{Epoch 3} \\
\midrule
Original      & 29.9 & 29.9 & 29.9 \\
Full Fine-tuning          & 30.5 & 31.1 & 31.1 \\
Only Region   & 27.4 & 26.8 & 25.6 \\
Freeze Region & \textbf{36.0} & \textbf{32.9} & \textbf{38.4} \\
\bottomrule
\end{tabularx}
\caption{
Pass@1 performance of Qwen2.5-1.5B on HumanEvalPack after training on Python MBPP examples using the top-5\% parameter region. Scores are percentages over 164 problems. Only Region trains only the selected region; Freeze Region freezes the selected region and trains the remaining parameters.
}
\label{tab:freeze-training-results}
\end{table}

\paragraph{Interactive Parameter-level Intervention}
Table~\ref{tab:freeze-training-results} reports the results of different parameter-level training strategies. Full fine-tuning provides a modest improvement over the original model, whereas training only the selected region leads to lower performance across epochs. In contrast, freeze-region training achieves the best result, suggesting that preserving the localized region while updating the remaining parameters can be more effective than directly training only the selected region.

These results show that Parametric Studio supports quantitative comparison of parameter-level training configurations and allows users to examine how different interventions on localized regions affect model behavior. The knob-based intervention interface for zeroing out selected top-$k\%$ regions is provided in Appendix~\ref{app:knob-based-intervention}.

\begin{figure}[h]
\centering
\begin{tikzpicture}
\begin{axis}[
    xbar stacked,
    width=\columnwidth,
    height=5.2cm,
    xmin=0,
    xmax=45,
    xlabel={Number of responses},
    symbolic y coords={
        Reliability,
        Performance,
        Visualization,
        Usability,
        Usefulness
    },
    ytick=data,
    y dir=reverse,
    bar width=10pt,
    enlarge y limits=0.15,
    legend style={
        at={(0.5,-0.22)},
        anchor=north,
        legend columns=5,
        font=\scriptsize,
        draw=none
    },
    tick label style={font=\scriptsize},
    label style={font=\scriptsize},
    yticklabel style={font=\scriptsize},
    xtick={0,10,20,30,40},
    nodes near coords,
    nodes near coords align={center},
    every node near coord/.append style={font=\tiny},
]
% Rating 5
\addplot coordinates {
    (21,Reliability)
    (21,Performance)
    (19,Visualization)
    (16,Usability)
    (27,Usefulness)
};
% Rating 4
\addplot coordinates {
    (11,Reliability)
    (16,Performance)
    (18,Visualization)
    (14,Usability)
    (12,Usefulness)
};
% Rating 3
\addplot coordinates {
    (12,Reliability)
    (6,Performance)
    (8,Visualization)
    (10,Usability)
    (6,Usefulness)
};
% Rating 2
\addplot coordinates {
    (1,Reliability)
    (2,Performance)
    (0,Visualization)
    (5,Usability)
    (0,Usefulness)
};
% Rating 1
\addplot coordinates {
    (0,Reliability)
    (0,Performance)
    (0,Visualization)
    (0,Usability)
    (0,Usefulness)
};
\legend{5,4,3,2,1}
\end{axis}
\end{tikzpicture}
\caption{
Likert-scale response distribution for each user study dimension. Bars show the number of responses assigned to each rating: 5 = \emph{Strongly Agree}, 4 = \emph{Agree}, 3 = \emph{Neutral}, 2 = \emph{Disagree}, and 1 = \emph{Strongly Disagree}.
}
\label{fig:user-study-likert}
\end{figure}
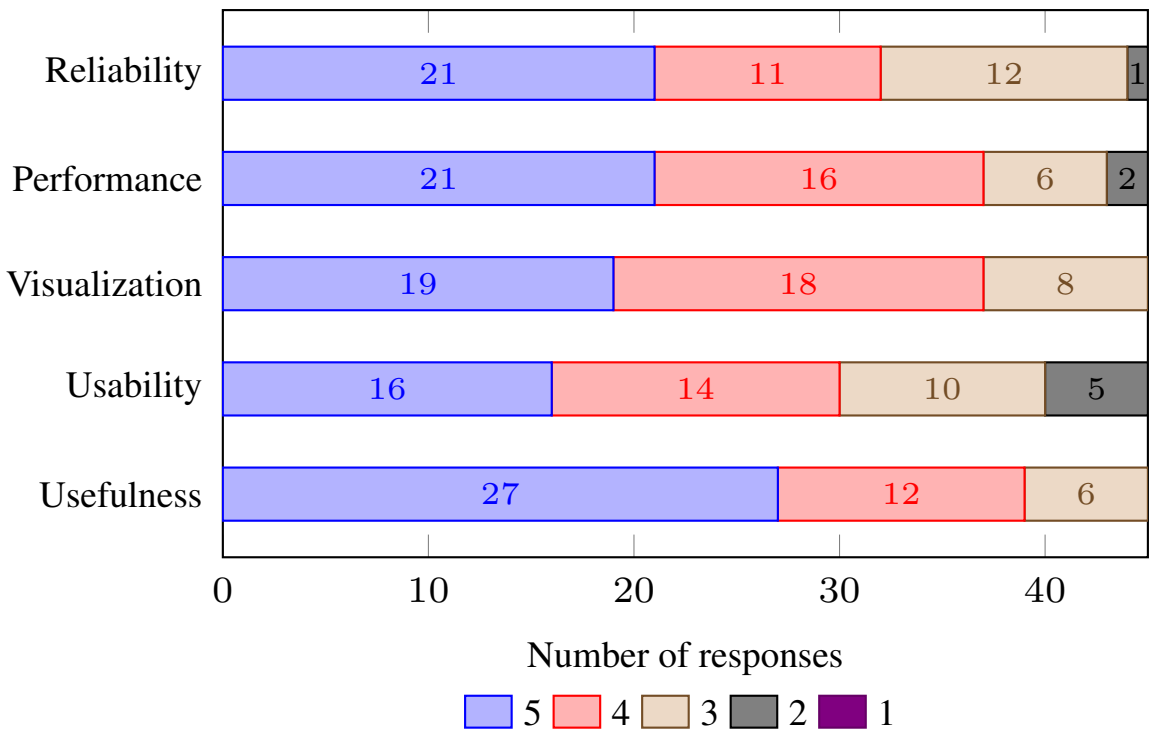

\subsection{User Study}
We conduct a pilot user study to evaluate the practical usability of Parametric Studio as an interactive demo system for parameter-level analysis. The study involved nine participants who interacted with the system and completed a post-study questionnaire. Participants explored the functions of Parametric Studio, including parameter region visualization, prompt-dependent analysis, and parameter-level control.

The questionnaire consists of 25 items across five evaluation dimensions: usefulness, usability, visualization, performance, and reliability. Each item was rated on a five-point Likert scale, where 5 denotes \emph{Strongly Agree} and 1 denotes \emph{Strongly Disagree}. Figure~\ref{fig:user-study-likert} shows the distribution of responses across the five dimensions.

Overall, participants gave positive ratings to Parametric Studio, with responses concentrated in ratings 4 and 5 across most dimensions. Usefulness received the strongest responses, suggesting that participants found the system valuable for parameter-region exploration and comparison. Usability showed a broader distribution, indicating that onboarding, setup, and advanced configuration remain areas for future improvement. The complete questionnaire items are provided in Appendix~\ref{app:user-study-questionnaire}.

\section{Conclusion}
We introduced \textit{Parametric Studio}, an interactive system that unifies capability localization, real-time visualization, and parameter-level intervention to explore LLM capabilities. Using coding as an initial case study, we demonstrated its effectiveness across diverse models. Designed to easily extend to future capabilities, this framework provides a practical, complementary platform for interactively understanding LLM parameter spaces.

% This work was supported by Korea Internet \& Security Agency (KISA) grant funded by the Korea government (PIPC) (No.RS-2026-25526342, Development of Technologies for Preventing Sensitive Information Inference and Risk Assessment in Foundation Model Operations), and by the National Research Foundation of Korea (NRF) grant funded by the Korea government (MSIT) (RS-2026-25483747).

\section*{Limitations}
Parametric Studio has several limitations. First, the current system requires access to internal model weights, gradients, and activation signals, restricting its applicability to open-weight LLMs. Models that are only accessible through APIs cannot currently be analyzed within our framework.

Second, the effectiveness of Parametric Studio depends on the availability of reliable capability localization methods. In this work, we present coding capability as an initial case study because prior work has established localized parameter representations and validated their functional relevance. Extending the same workflow to other capabilities requires similarly reliable methods for identifying capability-specific parameter regions.

Third, the identified parameter regions depend on the data used to compute parameter importance scores. If the localization dataset is limited or does not adequately represent the target capability, the resulting parameter regions may not fully capture the corresponding internal representations.

Finally, although parameter-level intervention provides useful evidence for investigating the functional roles of localized parameter regions, the observed behavioral changes should not be interpreted as complete causal explanations of model capabilities. Developing more rigorous methods for validating causal relationships between parameter regions and model behaviors remains an important direction for future work.

\section*{Ethical Considerations}
Parametric Studio is intended as a research tool for analyzing and understanding capability-specific parameter representations in open-weight LLMs. Since parameter-level interventions can alter model behavior in unintended ways, the system is designed for controlled analysis rather than direct deployment. Users should carefully evaluate both intended and unintended behavioral changes before using any intervened model outside the analysis environment.

The tool may also reveal parameter regions that are important for specific capabilities. Such information should be used responsibly for interpretability, debugging, and controlled experimentation, rather than for degrading model behavior or bypassing safety mechanisms. We encourage users to report intervention results with sufficient context, including the selected parameter region, intervention ratio, evaluation setting, and observed behavioral changes.

\section*{Acknowledgements}
This work was supported by the Korea Internet \& Security Agency (KISA) grant funded by the Korea government (PIPC) (No. RS-2026-25526342, Development of Technologies for Preventing Sensitive Information Inference and Risk Assessment in Foundation Model Operations). This work was also supported by the National Research Foundation of Korea (NRF) grant funded by the Korea government (MSIT) (RS-2026-25483747). This research was supported by the Culture, Sports and Tourism R\&D Program through the Korea Creative Content Agency grant funded by the Ministry of Culture, Sports and Tourism in 2026 (Project Name: Develop AI agent technology to connect knowledge through public cultural facility-based discussion and communication, Project Number: RS-2026-25520645). This work was additionally supported by the Institute of Information \& communications Technology Planning \& Evaluation (IITP, AI Computing Support Project for R\&D) grant funded by the Korea government (MSIT) (High-Performance Research AI Computing Infrastructure Support at the 2 PFLOPS Scale, RS-2026-25505492). Lastly, we gratefully acknowledge VESSL for providing GPU resources.

\bibliography{custom}

\clearpage

\appendix
\section{Parametric Studio Overview}
\label{app:parametric-studio-overview}

\begin{figure}[h]
    \centering
    \includegraphics[width=\columnwidth]{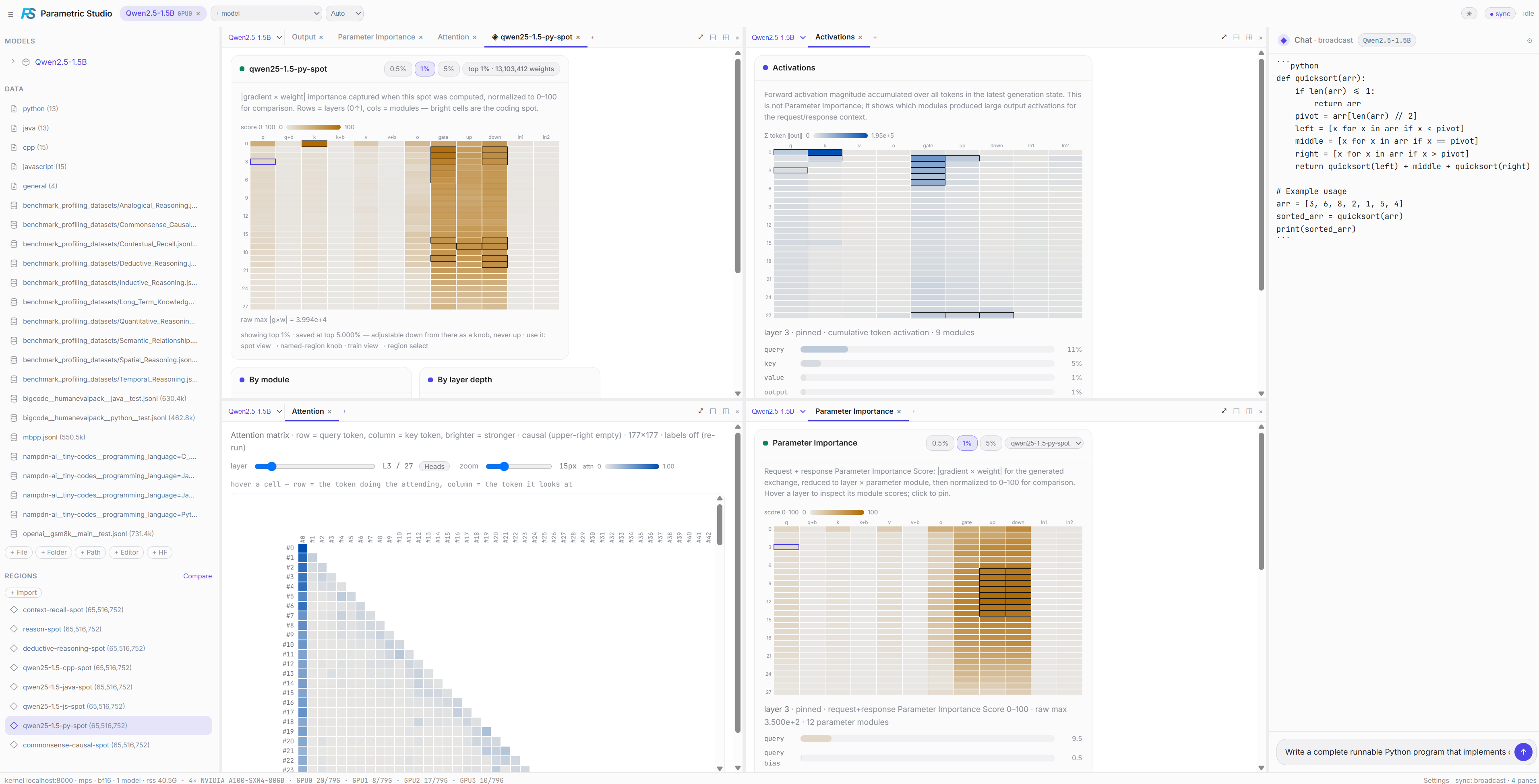}
    \caption{
    Overview of the Parametric Studio interface. The interface provides a unified workspace where users can inspect parameter regions, runtime signals, prompt-specific importance patterns, and generated outputs in a single view.
    }
    \label{fig:parametric-studio-overview}
\end{figure}

\section{Additional Analyses and Validation}

\begin{figure}[h]
    \centering

    \begin{subfigure}{0.48\columnwidth}
        \centering
        \includegraphics[width=\linewidth]{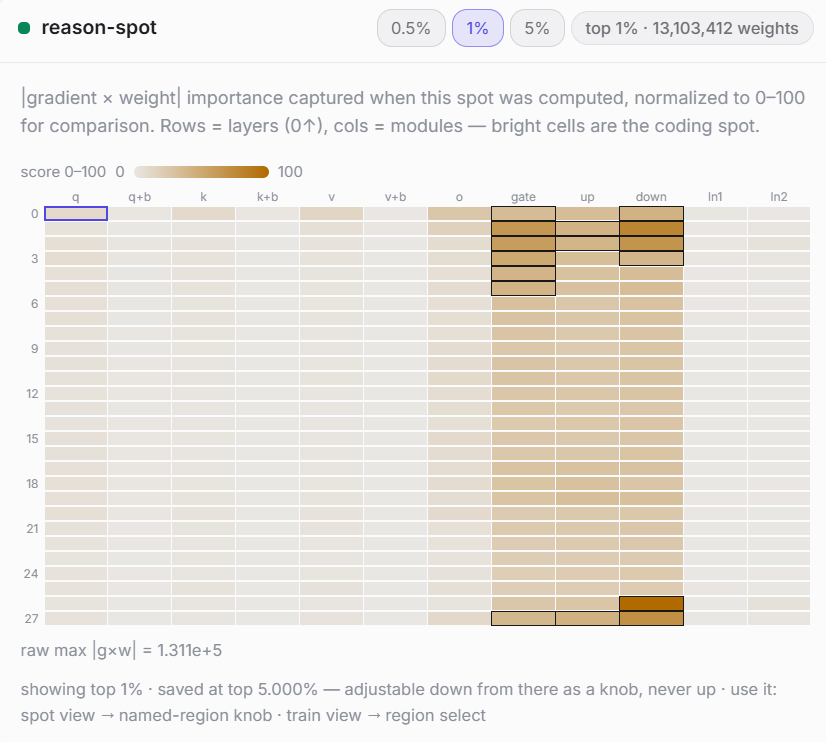}
        \caption{Reasoning}
        \label{fig:reason-spot}
    \end{subfigure}
    \hfill
    \begin{subfigure}{0.48\columnwidth}
        \centering
        \includegraphics[width=\linewidth]{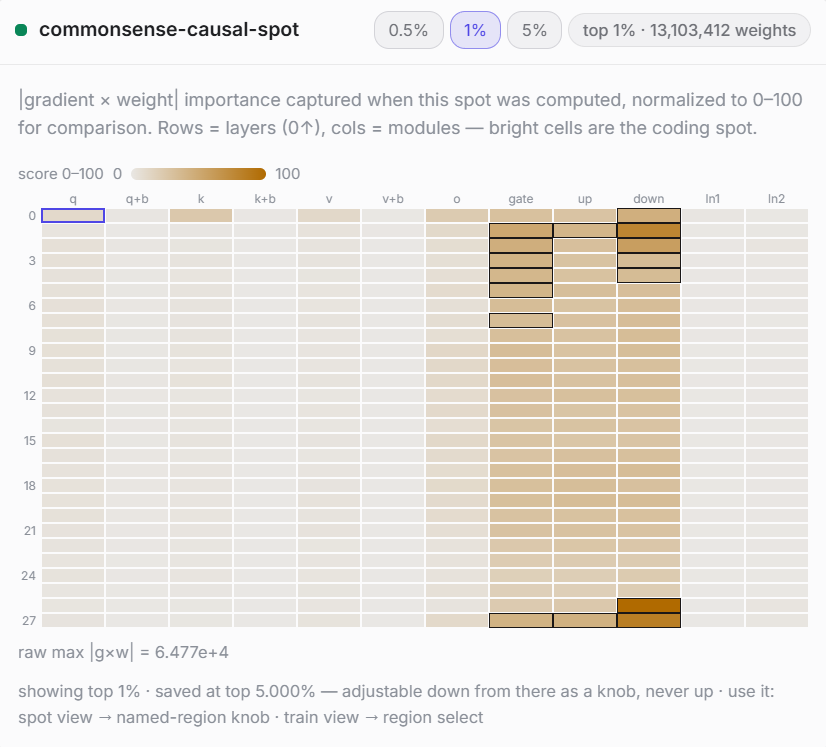}
        \caption{Commonsense Causality}
        \label{fig:commonsense-causal-spot}
    \end{subfigure}

    \vspace{0.5em}

    \begin{subfigure}{0.48\columnwidth}
        \centering
        \includegraphics[width=\linewidth]{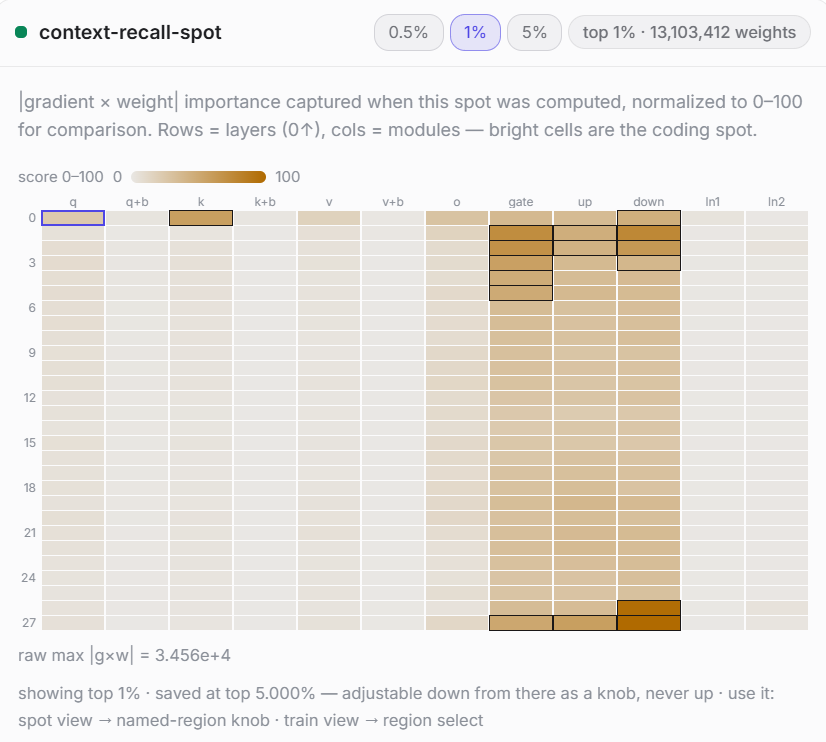}
        \caption{Context Recall}
        \label{fig:context-recall-spot}
    \end{subfigure}
    \hfill
    \begin{subfigure}{0.48\columnwidth}
        \centering
        \includegraphics[width=\linewidth]{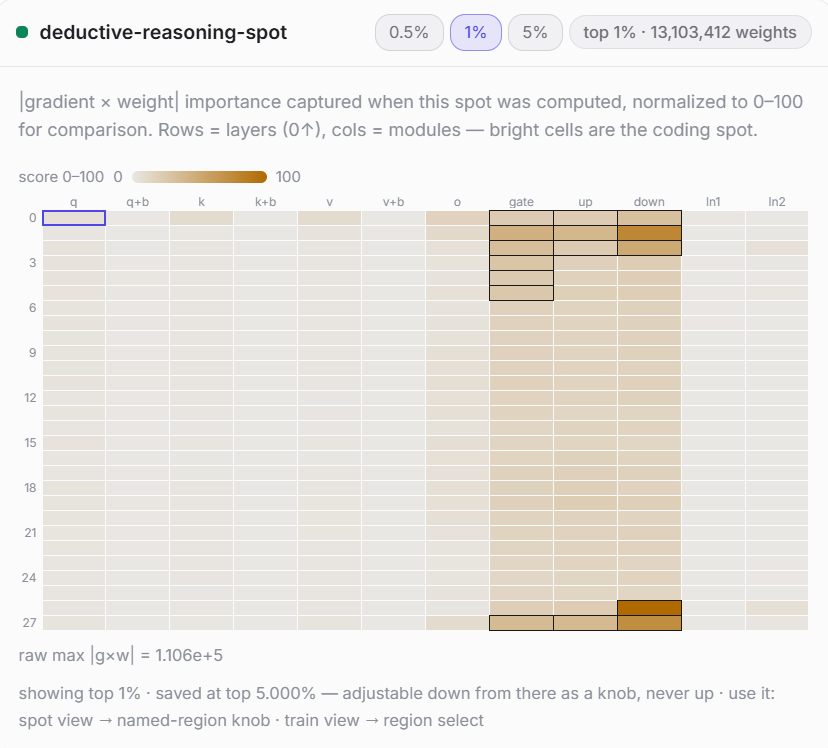}
        \caption{Deductive Reasoning}
        \label{fig:deductive-reasoning-spot}
    \end{subfigure}

    \caption{
    Parameter region visualizations for four capability-specific regions derived from the Benchmark Profiling abilities. Each map shows the normalized gradient-weight importance score, $|\nabla_{\theta}\mathcal{L} \cdot \theta|$, aggregated by layer and module. Darker cells indicate layer-module regions with higher importance for the corresponding capability.
    }
    \label{fig:ability-spots}
\end{figure}

\subsection{Additional Capability-specific Parameter Regions}
\label{app:additional-capability-regions}

To further demonstrate that Parametric Studio can support parameter-level analysis beyond coding capability, we provide additional visualizations of capability-specific parameter regions derived from the Benchmark Profiling abilities~\cite{kim2025benchmark}. Figure~\ref{fig:ability-spots} shows parameter region visualizations for reasoning, commonsense causality, context recall, and deductive reasoning.

These examples illustrate that Parametric Studio can visualize and compare localized parameter regions associated with diverse capabilities within the same interface. By inspecting the layer-wise and module-wise distributions of these regions, users can examine how different capabilities are represented across the model and use them as references for subsequent prompt-specific comparison and intervention.

\begin{figure}[h]
    \centering
    \setlength{\tabcolsep}{1pt}

    \begin{subfigure}{0.49\columnwidth}
        \centering
        \includegraphics[width=\linewidth]{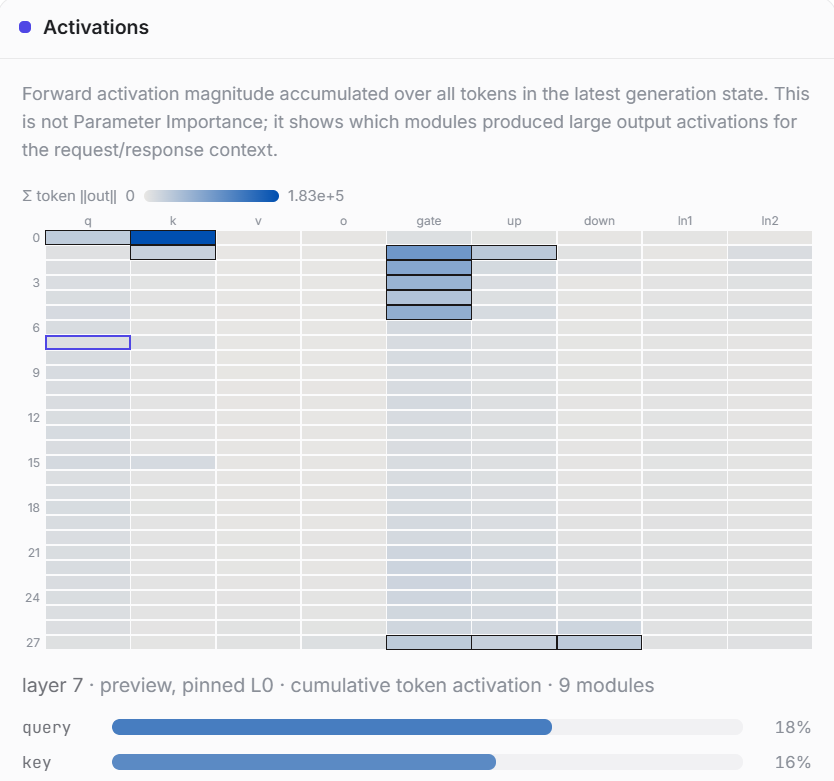}
        \caption{Qwen2.5}
        \label{fig:act-qwen25}
    \end{subfigure}
    \hfill
    \begin{subfigure}{0.49\columnwidth}
        \centering
        \includegraphics[width=\linewidth]{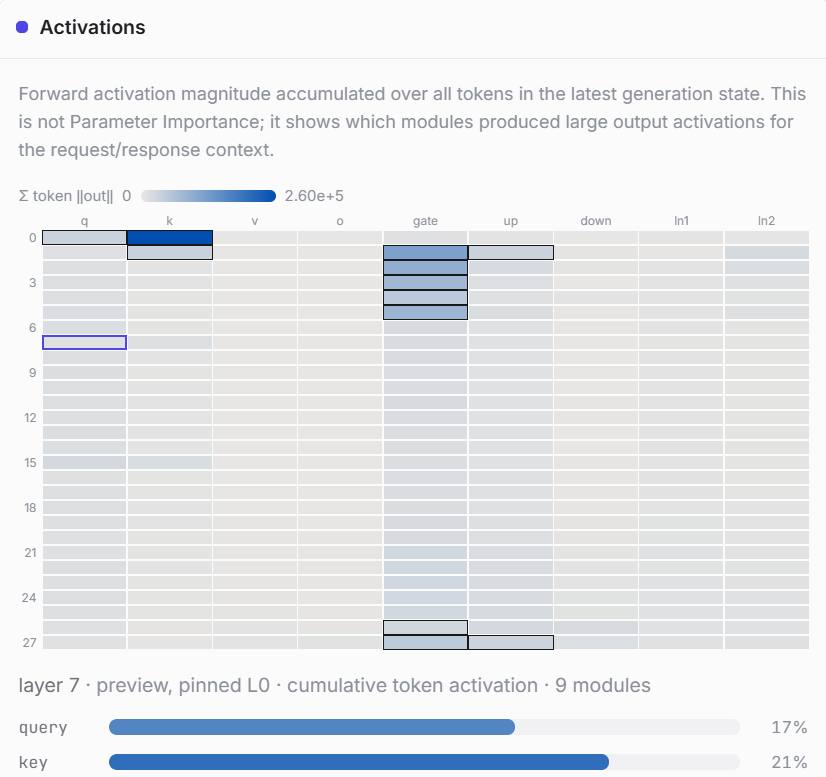}
        \caption{Qwen2.5-Coder}
        \label{fig:act-qwen-coder}
    \end{subfigure}

    \vspace{0.3em}

    \begin{subfigure}{0.49\columnwidth}
        \centering
        \includegraphics[width=\linewidth]{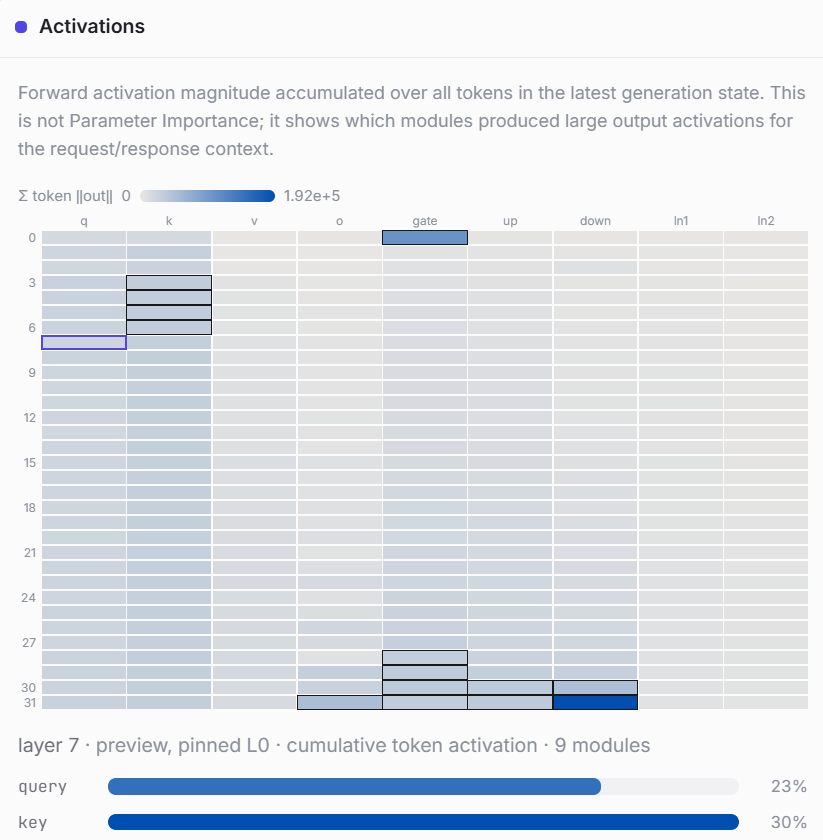}
        \caption{DeepSeek}
        \label{fig:act-deepseek}
    \end{subfigure}
    \hfill
    \begin{subfigure}{0.49\columnwidth}
        \centering
        \includegraphics[width=\linewidth]{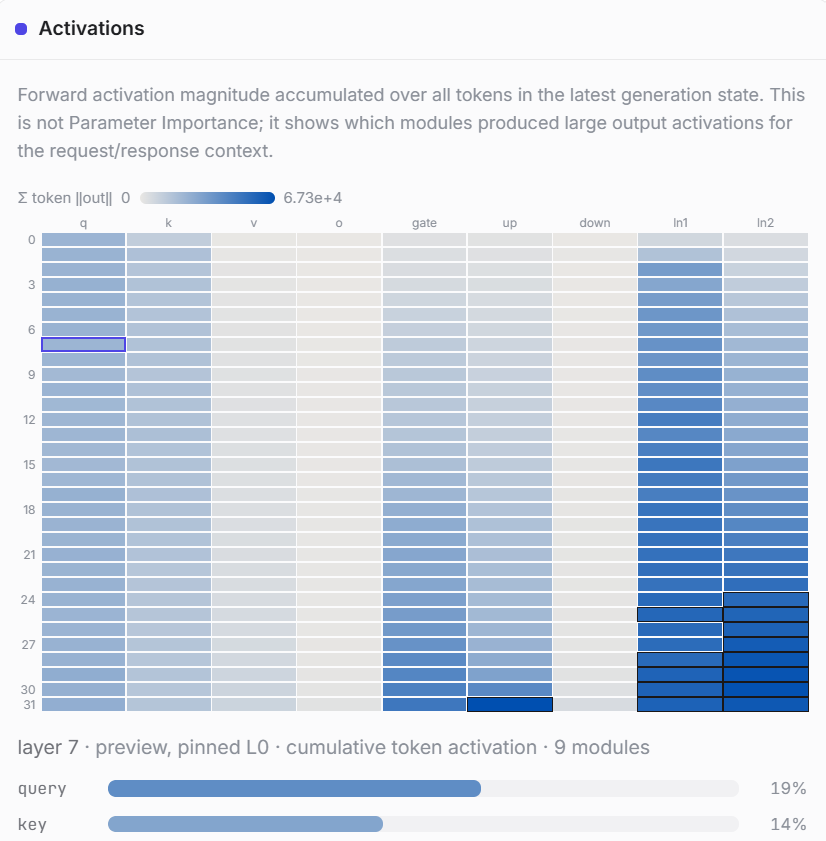}
        \caption{Mistral}
        \label{fig:act-mistral}
    \end{subfigure}

    \caption{
    Runtime activation maps for four models under the same Python quicksort prompt. 
    The panels correspond to (a) Qwen2.5-1.5B, (b) Qwen2.5-Coder-1.5B-Instruct, (c) DeepSeek-Coder-6.7B-Base, and (d) Mistral-7B-v0.3. 
    Each map shows cumulative forward activation magnitudes aggregated over generated tokens, where darker cells indicate higher activation magnitudes.
    }
    \label{fig:activation-comparison-quicksort}
\end{figure}

\subsection{Runtime Activation Comparison across Models}
\label{app:runtime-activation-comparison}

To supplement the prompt-specific analysis in the main paper, we provide additional runtime activation visualizations across multiple models. Figure~\ref{fig:activation-comparison-quicksort} shows activation maps for four models under the same Python quicksort prompt. The maps summarize cumulative forward activation magnitudes aggregated over generated tokens, with darker cells indicating higher activation magnitudes.

These visualizations allow users to compare how different models respond internally to the same input. By inspecting activation distributions across models, Parametric Studio supports exploratory analysis of model-specific internal behavior within a unified interface.

\begin{figure}[h]
    \centering
    \includegraphics[width=\columnwidth]{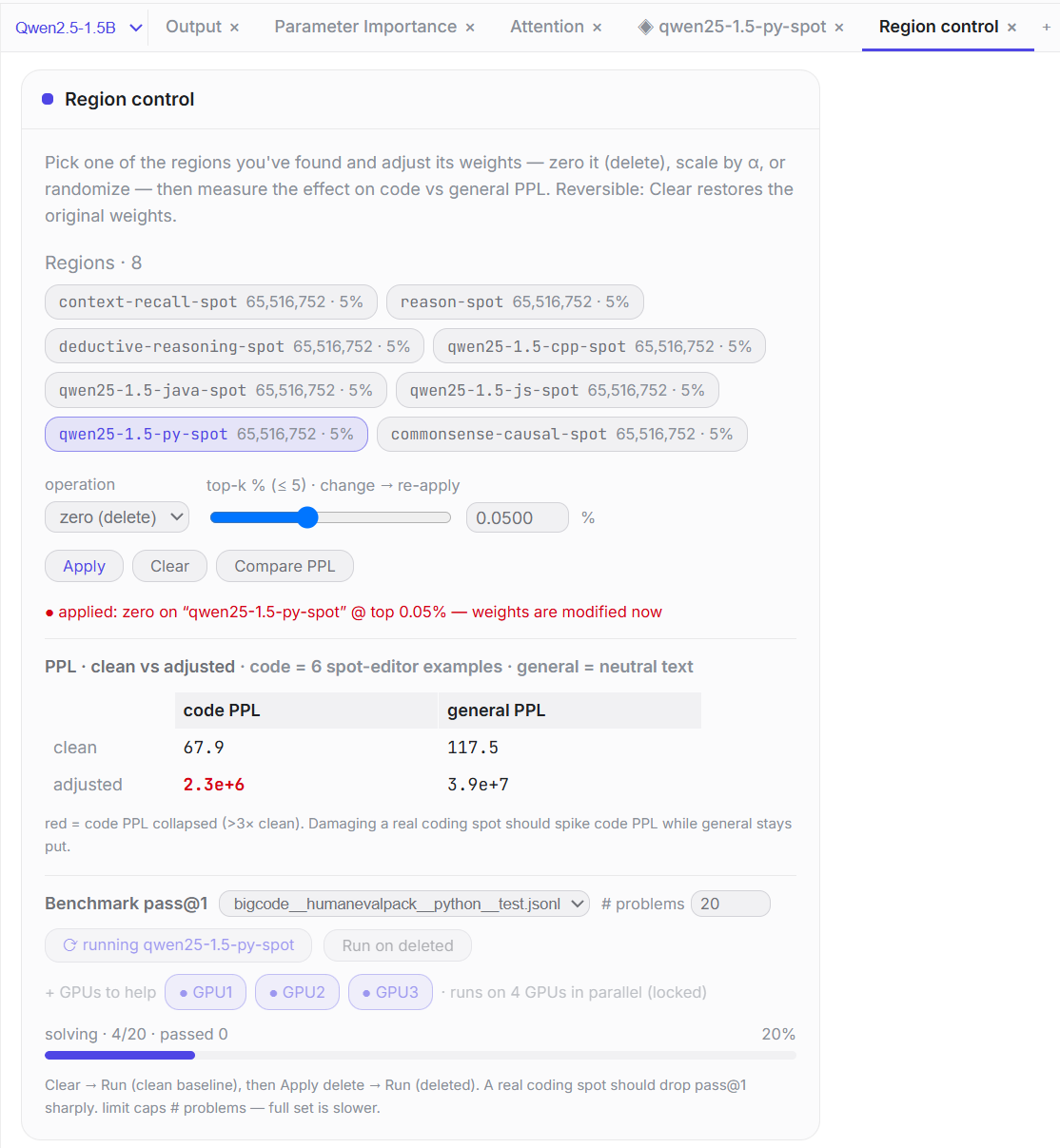}
    \caption{
    Knob-based region intervention interface in Parametric Studio. Users can select a localized parameter region, choose the top-$k\%$ subset of the region, set the selected weights to zero, and evaluate the resulting changes in perplexity and benchmark performance.
    }
    \label{fig:knob-based-intervention}
\end{figure}

\subsection{Knob-based Region Intervention}
\label{app:knob-based-intervention}

Parametric Studio also supports knob-based intervention for testing the functional effect of localized parameter regions. As shown in Figure~\ref{fig:knob-based-intervention}, users can select one of the saved regions, adjust the top-$k\%$ ratio, and apply an intervention operation to the selected parameters. In this example, the selected top-$k\%$ parameters are set to zero, allowing users to examine how removing a localized region affects model behavior.

After the intervention, Parametric Studio compares the original and adjusted models using both perplexity-based diagnostics and benchmark evaluation. The interface reports changes in code perplexity and general perplexity, enabling users to inspect whether the intervention primarily affects the target capability or broadly disrupts the model. It also supports benchmark evaluation after the intervention, allowing users to measure the effect of deleting the selected region on task-level performance.

\section{User Study Questionnaire}
\label{app:user-study-questionnaire}

Table~\ref{tab:user-study-questionnaire} details the individual questionnaire items used to assess each evaluation dimension in the user study.

\begin{center}
\scriptsize
\setlength{\tabcolsep}{4pt}
\renewcommand{\arraystretch}{1.12}
\begin{tabularx}{\columnwidth}{lY}
\toprule
\textbf{ID} & \textbf{Questionnaire Item} \\
\midrule

\multicolumn{2}{c}{\textbf{Usefulness}} \\
\midrule
U1 & The tool provides useful features for exploring important parameter regions inside LLMs. \\
U2 & The knob-based interface is useful for directly manipulating model parameters and immediately observing their effects. \\
U3 & The tool is useful for opening and comparing multiple models, such as DeepSeek, Mistral, and Qwen, at the same time. \\
U4 & The ability to save language-specific or domain-specific parameter regions and reuse them with different region ratios is useful for research workflows. \\
U5 & Compared to writing scripts manually, the tool helps reduce the time required for parameter-level experiments. \\

\midrule
\multicolumn{2}{c}{\textbf{Usability}} \\
\midrule
S1 & The main features, such as model loading, parameter region computation, and result saving, are easy to find and learn when using the tool for the first time. \\
S2 & The dataset loading process, including file upload and Hugging Face dataset loading and filtering, is convenient. \\
S3 & The remote GPU server connection process, including SSH setup and reconnection, is simple. \\
S4 & The screen layout, including model tabs, panel arrangement, and data or region lists, is intuitive. \\
S5 & When an error occurs, the error messages make it easy to understand and resolve the problem. \\

\midrule
\multicolumn{2}{c}{\textbf{Visualization}} \\
\midrule
V1 & The parameter region map, shown as a layer-by-module importance grid, helps users understand the internal structure of the model. \\
V2 & The region comparison visualization is effective for comparing parameter regions from multiple languages or datasets using different colors. \\
V3 & The intersection and shared-importance indicators between parameter regions are helpful for analysis. \\
V4 & The visualizations of attention, activation, and logit lens during generation are easy to understand. \\
V5 & The visualization results help users decide which parameter regions to manipulate in subsequent experiments. \\

\midrule
\multicolumn{2}{c}{\textbf{Performance and Responsiveness}} \\
\midrule
P1 & The tool clearly shows model loading progress, such as download percentage and GPU loading status. \\
P2 & The parameter region computation speed and progress indicators are satisfactory. \\
P3 & Saving parameter regions and adjusting region ratios without recomputation is responsive. \\
P4 & The text generation speed and streaming display are satisfactory. \\
P5 & The Freeze/Train setting is useful for training or freezing specific parameter regions. \\

\midrule
\multicolumn{2}{c}{\textbf{Reliability and Overall Satisfaction}} \\
\midrule
R1 & The results shown by the tool, such as parameter region locations, PPL changes, and evaluation scores, are trustworthy. \\
R2 & The tool is stable during long-term use, without crashes or freezes. \\
R3 & The reversible knob correctly restores parameters after manipulation. \\
R4 & I would recommend this tool to other researchers. \\
R5 & Overall, I am satisfied with Parametric Studio. \\

\bottomrule
\end{tabularx}

\captionof{table}{
Questionnaire items used in the user study. Items are grouped into five evaluation dimensions and rated on a five-point Likert scale.
}
\label{tab:user-study-questionnaire}
\end{center}

\end{document}